\documentclass[letterpaper]{article}
\usepackage{aaai2027}
\usepackage[hyphens]{url}
\usepackage{graphicx}
\usepackage{natbib}
\usepackage{caption}
\usepackage{algorithm}
\usepackage{algpseudocode}
\usepackage{amsmath,amssymb,amsthm}
\usepackage{booktabs}
\newtheorem{proposition}{Proposition}

\newtheorem{corollary}{Corollary}

\title{Good Solutions Are Not Always Worth Expanding:\\
Beyond Current-Front Selection in Pareto Rule-Set Search}
\author{
    Linge Li\textsuperscript{\rm 1,2,3,5},
    Xuejun Cheng\textsuperscript{\rm 3,4}\protect\thanks{Corresponding author.},
    Fanshuang Kong\textsuperscript{\rm 4},
    Ningquan Weng\textsuperscript{\rm 1,2,5,6}
}
\affiliations{
    \textsuperscript{\rm 1}Key Laboratory of Atmospheric Optics, Anhui Institute of Optics and Fine Mechanics,\\
    Hefei Institutes of Physical Science, Chinese Academy of Sciences, Hefei, China\\
    \textsuperscript{\rm 2}University of Science and Technology of China, Hefei, China\\
    \textsuperscript{\rm 3}DiDi Global Inc., Beijing, China\\
    \textsuperscript{\rm 4}Beihang University, Beijing, China\\
    \textsuperscript{\rm 5}Advanced Laser Technology Laboratory of Anhui Province, Hefei, China\\
    \textsuperscript{\rm 6}School of Environmental Science and Optoelectronic Technology,\\
    University of Science and Technology of China, Hefei, China\\
    llg1103@mail.ustc.edu.cn, chengxuejun@didiglobal.com, kongfs@buaa.edu.cn, wnq@aiofm.ac.cn
}

\begin{document}
\maketitle

\begin{abstract}
In add-only Pareto rule-set search, parents are commonly selected from the current front by hypervolume contribution (HVC), implicitly treating current contribution as a proxy for expansion value. For disjunctive precision--recall objectives over a fixed rule pool, however, objective vectors omit coverage identities: objective-tied rule sets can respond differently to the same addition, and an existing dominance relation can reverse. We further show that no deterministic ranking based only on current objectives and the current front can universally recover the ordering of one-step expansion gains. Motivated by this information boundary, we propose InTimeRS, which separates output archiving from expansion eligibility through a broader expansion pool, validation- and coverage-aware parent selection, and optional response-based width adaptation. Exhaustive enumeration confirms the structural phenomena and shows that current-front-only expansion can miss reachable exact-front outcomes. Experiments comparing five methods over five paired trials on each of six datasets show that InTimeRS achieves the highest mean test hypervolume on all six datasets.
\end{abstract}

\section{Introduction}
\label{sec:introduction}

Motivated by interpretable classification, we study Pareto rule-set search
under a precision--recall trade-off. Rule sets make predictions auditable and
allow practitioners to choose operating points suited to their application~\cite{LakkarajuBachLeskovec2016DecisionSets,LiEtAl2022CRSL}. Given a fixed rule pool,
add-only Pareto search constructs candidate rule sets. Pareto rule-set
search typically selects a subset of current-front rule
sets for expansion based on hypervolume contribution (HVC), as exemplified by
PORS~\cite{wen2024pors}. Each partial rule set is
therefore both a current solution and a construction state for the next round.
This dual role raises the central question of our work: does current objective
contribution determine the gain obtained by expanding a rule set?

The fixed 18-rule Australian block gives a concrete counterexample.
Singleton $S_F=\{r_{2,3}\}$ at $(0.9750,0.1990)$ strictly dominates
$S_D=\{r_{1,5}\}$ at $(0.9615,0.1276)$. Adding the same admissible rule
$q=r_{1,2}$ yields $(0.9583,0.2347)$ and $(0.9615,0.2551)$, respectively,
so their order reverses. Because current-front selection is made before these
children are observed, the expansion decision can remove $S_D$ before its
successor becomes visible.

The source of this discrepancy is structural. Precision and recall retain
aggregate coverage counts, whereas a rule addition depends on the intersections
between instance-level coverage sets. Objective-tied rule sets can therefore
respond differently to the same addition, and a current dominance relation can
disappear or reverse after a common addition. Empirical audits confirm these
phenomena (Table~\ref{tab:australian-structural-observations}). The analysis also
establishes an information boundary: current objectives and the current front
cannot universally determine the ordering of one-step expansion gains.

This boundary connects the structural result to finite-width search. We call
repeated expansion of highly overlapping directions after their marginal gain
has decayed \emph{redundant commitment}. Non-unique rule-addition outcomes
explain why it can arise: candidates at the same objective coordinates may
still lead to different descendants. We call allocating expansion to a
currently preferred parent while an excluded parent can produce a superior
successor \emph{harmful commitment}. Dominance reversal supplies the minimal
witness for this second pattern. Complete traces record overlapping expansion
episodes and paired training-validation HV responses as empirical diagnostics.
The structural witnesses explain expansion reachability; the trace
diagnostics summarize observed responses through the proxies in Section~\ref{sec:eligibility-results}; output archiving remains
based on nondominance.

InTimeRS follows this logic by separating output-archive membership
from expansion eligibility. Its expansion pool retains distinct objective-tied
and currently dominated candidates until the round's finite-width selection.
Its selector then combines training and validation HVC with observed coverage
to construct the expansion batch. After the batch is evaluated, the optional width policy uses the realized
validation-HV response to update a run-local width response model that chooses
later widths. The three components thus address candidate reachability,
candidate ordering, and the allocation of expansion capacity.

Our contributions can be summarized as follows:
\begin{itemize}
    \item For add-only disjunctive rule sets, we characterize unequal outcomes among objective-tied states, derive necessary and sufficient conditions for dominance reversal under a common addition, and establish the information boundary of objective-only expansion rankings. Exhaustive enumeration and audits across five Australian training trials confirm these structural phenomena and show that current-front-only expansion can miss reachable exact-front outcomes.
    \item We propose InTimeRS, which separates output archiving from expansion eligibility through a broader expansion pool, validation- and coverage-aware parent selection, and optional response-based width adaptation. In a five-method comparison on six datasets, with five paired trials per dataset, InTimeRS achieves the highest mean test HV on all six datasets. A request-matched Australian comparison isolates the effect of broader eligibility under both ranking configurations.
\end{itemize}

\section{Related Work}
\label{sec:related}

\paragraph{Rule-set search.}
Rule-set learners balance predictive quality, sparsity, and diversity~\cite{
LakkarajuBachLeskovec2016DecisionSets,WangEtAl2017BRS,
ZhangGionis2020DiverseRuleSets}. Constructive methods use joint generation and
selection, staged evolution, or anytime Pareto construction~\cite{
LiEtAl2022CRSL,HeYu2026UREMOGA,ReynoldsCorneIglesia2009GRASP,
BaumHerboldSchneider2020GIMO}. PORS is closest: it selects current-front parents
with its HVC selector before evaluating children. It also offers equi-Jaccard and
$k$-medoids-Jaccard selectors~\cite{wen2024pors}. InTimeRS keeps tied or
dominated states eligible because descendants can depend on coverage identity.

\paragraph{Multiobjective expansion.}
NSGA-II and SMS-EMOA use sorting/crowding or HVC; APLS, MO-MCTS, decomposition,
novelty, diverse-parent selection, and archive reuse broaden exploration~\cite{
DebEtAl2002NSGAII,BeumeNaujoksEmmerich2007SMSEMOA,
DuboisLacosteLopezIbanezStutzle2015APLS,WangSebag2012MOMCTS,
ZhangLi2007MOEAD,LehmanStanley2011Novelty,
CovantesOsunaEtAl2020ParentSelection,DoerrIvanKrejca2025BalancedNSGAII,
RenLiangLiQian2026ArchiveReuse}. QPLS queues improvements to prevent premature
exclusion of dominated solutions~\cite{InjaEtAl2014QPLS}. Double-archive PLS keeps unexplored candidates in a separate archive~\cite{MalerSrivastav2016DAPLS}. Multimodal
multiobjective optimization preserves decision-distinct solutions overlapping
in objective space~\cite{TanabeIshibuchi2020Review,
PengIshibuchi2021Niching}. \citet{ijcai2024p775} prove runtime
benefits of maintaining diversity for crossover on specific multimodal
problems. InTimeRS specifically characterizes, for add-only
disjunctive rule sets, when coverage-distinct tied or dominated states yield
unequal marginal changes or dominance reversal after a common addition. These
conditions motivate retaining such states under finite width; ranking also uses
observed coverage relative to the archive and selected candidates as a
diversity heuristic.

\paragraph{Learning during search.}
Adaptive methods reallocate effort, value parents via offspring, or choose
operators contextually~\cite{ZhangLiuLi2009MOEADDRA,
LoshchilovSchoenauerSebag2011ParentSelection,
AlmeidaEtAl2020MABHyperheuristics}; learned configuration and learning-to-search
train reusable policies~\cite{XueEtAl2022MADAC,ChenTian2019L2O}. InTimeRS instead
fits a fresh within-search model to validation-HV responses and changes only
$k_t$; ordering remains heuristic.

\section{Problem Formulation}
\label{sec:problem}

\paragraph{Bi-objective rule-set selection.}
Let $\mathcal R=\{r_1,\ldots,r_m\}$ be a fixed finite candidate-rule pool.
On split $d\in\{\mathrm{tr},\mathrm{va},\mathrm{te}\}$,
let $\mathbf x_i^d$ denote instance $i$ and $\mathcal I_d^+,\mathcal I_d^-$
the positive and negative index sets, which partition the data, with
$|\mathcal I_d^+|>0$. Rule $r$ covers
$C_d(r)=\{i:r(\mathbf x_i^d)=1\}$. Under disjunctive prediction,
$C_d(S)=\bigcup_{r\in S}C_d(r)$ and
$C_d^\pm(X)=C_d(X)\cap\mathcal I_d^\pm$ for a rule or rule set $X$.

Set $\Omega_L=\{S\subseteq\mathcal R:1\leq|S|\leq L\}$,
$T_d(S)=|C_d^+(S)|$, and $F_d(S)=|C_d^-(S)|$. We solve
\begin{equation}
 \max_{S\in\Omega_L}\ \mathbf f_{\rm tr}(S),\qquad
 \mathbf f_d(S)=\left(\frac{T_d(S)}{T_d(S)+F_d(S)},\
 \frac{T_d(S)}{|\mathcal I_d^+|}\right),                    \label{eq:rule_set_formulation}
\end{equation}
maximizing precision and recall; precision is zero for empty coverage.
Write $S\succ_dT$ if $\mathbf f_d(S)$ is componentwise no smaller than
$\mathbf f_d(T)$ and strictly larger in one component. For
$\mathcal Q\subseteq\Omega_L$, let $\operatorname{ND}_d(\mathcal Q)$ be
its nondominated rule sets and
$\mathcal F_d(\mathcal Q)=\{\mathbf f_d(S):S\in\operatorname{ND}_d(\mathcal Q)\}$
their front; $\mathcal F_d(\Omega_L)$ is the exact front.
We retain the identities of distinct rule subsets sharing an objective point.
InTimeRS uses validation to guide expansion decisions, whereas test data
never affect search.

\paragraph{Dominance reversal on Australian.}
The Australian training split contains
$|\mathcal I_{\rm tr}^+|=196$ positive instances.
For $S_F=\{r_{2,3}\}$, $(T_{\rm tr},F_{\rm tr})=(39,1)$, whereas
$S_D=\{r_{1,5}\}$ has $(25,1)$; Eq.~\eqref{eq:rule_set_formulation}
therefore gives $S_F\succ_{\rm tr}S_D$. For the common feasible addition
$q=r_{1,2}\notin S_F\cup S_D$, the two descendants have counts
$(46,2)$ and $(50,2)$, respectively, so
$S_D\cup\{q\}\succ_{\rm tr}S_F\cup\{q\}$.

\paragraph{Add-only constructive search.}
Starting from singletons, the search treats each $S\in\Omega_L$ with
$|S|<L$ as an expandable construction node whose children are
$\operatorname{Ch}(S)=\{S\cup\{r\}:r\in\mathcal R\setminus S\}$.
At round $t$, $\mathcal A_t^-$ is the preceding
training-nondominated archive, $\mathcal U_t$ the generated sets available
for expansion, and
$\mathcal A_t=\operatorname{ND}_{\rm tr}(\mathcal A_t^-\cup\mathcal U_t)$
the current output archive. The search chooses
$\mathcal B_t\subseteq\mathcal U_t$ with $|\mathcal B_t|\leq k_t$ and
sets $\mathcal A_{t+1}^-=\mathcal A_t$; its next expansion pool is
\begin{equation}
 \mathcal U_{t+1}=\operatorname{Distinct}\!\left(
 \bigcup_{S\in\mathcal B_t}\operatorname{Ch}(S)\right).
 \label{eq:constructive_search}
\end{equation}
$\operatorname{Distinct}$ removes only repeated copies of the same rule
subset; $\mathcal U_t$ may still contain training-objective ties and
dominated sets. 

For $\mathcal Z\subseteq[0,1]^2$, let $\operatorname{HV}(\mathcal Z)$ be
the area it dominates relative to $(0,0)$. For $S\notin\mathcal Q$, its
HVC relative to $\mathcal Q$ is
\begin{equation}
 \operatorname{HVC}_d(S\mid\mathcal Q)=
 \operatorname{HV}\!\left(\mathcal F_d(\mathcal Q\cup\{S\})\right)
 -\operatorname{HV}\!\left(\mathcal F_d(\mathcal Q)\right). \label{eq:hvc}
\end{equation}
Thus HVC depends on the comparison set $\mathcal Q$ but is available before
expansion. PORS HVC-SS greedily selects current-front candidates by their
marginal HVC relative to the preceding front and candidates already selected
in the round~\cite{wen2024pors}. Both the selected expansion set
$\mathcal B_t$ and the selection limit $k_t$ are fixed before child
objectives are observed.

\section{Analysis of Pareto Rule-Set Expansion}
\label{Analysis_of_Pareto_Rule-Set_Expansion}

\subsection{Expansion Gain and Structural Audit}
For $|S|<L$ and archive $\mathcal A$ on split $d$, define the one-step gain
\begin{equation}
G(S\mid\mathcal A)=\operatorname{HV}\!\left(\mathcal F_d(\mathcal A\cup\operatorname{Ch}(S))\right)
-\operatorname{HV}\!\left(\mathcal F_d(\mathcal A)\right).
\label{eq:one_step_expansion_gain}
\end{equation}
HVC is available before expansion (Eq.~\eqref{eq:hvc}), while $G$ requires evaluating the children. Both use the reference point $(0,0)$. Table~\ref{tab:australian-structural-observations} pools common additions within five Australian training blocks of 18 rules. Marginal divergence compares objective ties, and the dominance rows compare pruned states with strict archive dominators. Figure~\ref{fig:structural-examples} illustrates both effects.

\begin{figure*}[t]
\centering
\includegraphics[width=0.8\textwidth]{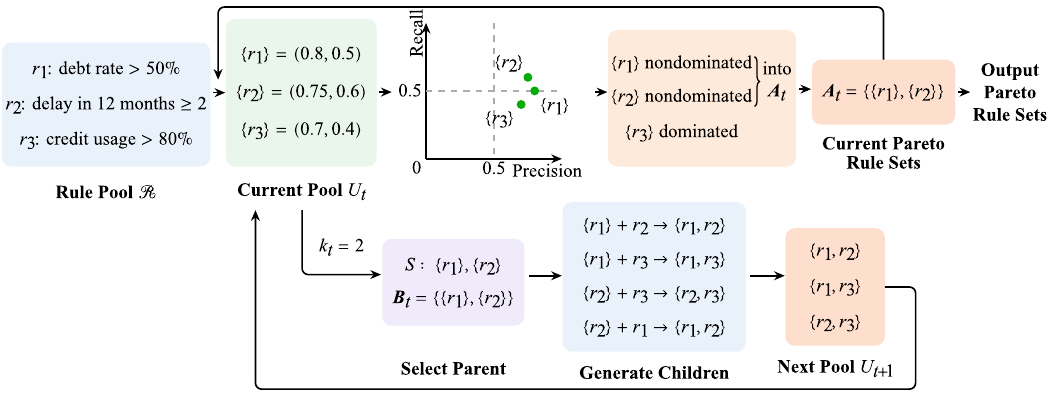}
\caption{InTimeRS separates archive updates from parent selection. With $k_t=2$, $m_t=2$ and $\eta=0.2$, there are zero reserved off-front seats and two nondominated candidates fill the batch. The dominated singleton $\{r_3\}$ remains in the eligible pool.}
\label{fig:intimers-overview}
\end{figure*}

In the same public block of 18 rules, enumeration of all $2^{18}-1=262{,}143$ nonempty sets yields 26 exact-front points and HV $0.884072$. Current-front-only expansion recovers 17 of the 26 exact-front points and attains HV $0.882591$. Over the 26 exact-front precision thresholds, front-only recall is lower at nine and equal at 17. The largest gap is $7.65$ percentage points at precision $\geq97/101$, with recall $49.49\%$ versus $41.84\%$, both using four rules. This training-block audit exhibits loss of reachability. Figure~\ref{fig:intimers-overview} previews how InTimeRS separates archive updates from parent selection.

\begin{table}[t]
\centering
\small
\setlength{\tabcolsep}{1mm}
\begin{tabular}{lrr}
\toprule
Phenomenon & Count / total & Rate \\
\midrule
Marginal divergence & 76,044,877 / 200,536,380 & 37.9\% \\
Dominance non-preservation & 163,725 / 2,159,936 & 7.6\% \\
Dominance reversal & 624 / 2,159,936 & 0.03\% \\
\bottomrule
\end{tabular}
\caption{Common-addition events in five Australian training blocks.}
\label{tab:australian-structural-observations}
\end{table}

\subsection{Coverage Overlap and Objective Ties}
\label{sec:structural-coverage}
On a fixed split with positive recall, precision and recall determine TP and FP counts while leaving coverage identities unspecified. For a feasible addition $e$, write $\omega_S^\pm=|C^\pm(e)\cap C^\pm(S)|$ and $\Delta\mathbf f(S,e)=\mathbf f(S\cup\{e\})-\mathbf f(S)$.

\begin{figure}[t]
    \centering
    \includegraphics[width=\columnwidth]{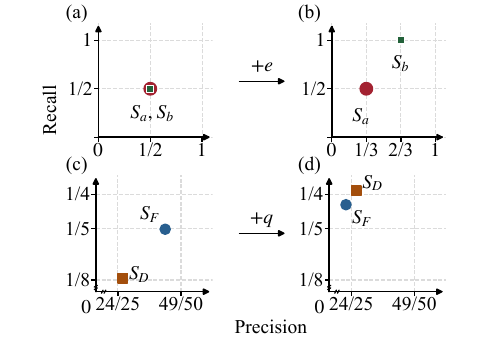}
    \caption{A common addition separates a synthetic tie (a--b) and reverses the Australian dominance relation (c--d).}
    \label{fig:structural-examples}
\end{figure}

\begin{proposition}[Non-unique Rule-Addition Outcomes]
\label{prop:equal_objective_divergence}
Let $S_a,S_b$ have equal objectives and positive recall, and let $e$ be feasible to add to both. Then
\begin{equation*}
\Delta\mathbf f(S_a,e)=\Delta\mathbf f(S_b,e)
\quad\Longleftrightarrow\quad
(\omega_{S_a}^+,\omega_{S_a}^-)=(\omega_{S_b}^+,\omega_{S_b}^-)\!.
\tag{4a}\label{eq:equal_objective_overlap_iff}
\end{equation*}
\end{proposition}
\begin{proof}
Both parents have the same counts $T>0$ and $F$. Let $N_+$ be the number of positive instances and $\delta_x^\pm=|C^\pm(e)|-\omega_{S_x}^\pm$ the new positive and negative counts for $S_x$. The difference in recall changes is $(\omega_{S_b}^+-\omega_{S_a}^+)/N_+$, so the recall changes agree exactly when the positive overlaps coincide. In that case write $\delta^+=\delta_a^+=\delta_b^+$ and $D_x=T+F+\delta^++\delta_x^-$. The difference in precision changes is
\[
\frac{(T+\delta^+)(\omega_{S_a}^--\omega_{S_b}^-)}{D_aD_b}.
\]
Since $T+\delta^+>0$ and $D_a,D_b>0$, this difference vanishes exactly when the negative overlaps coincide.
\end{proof}
In Figure~\ref{fig:structural-examples}(a--b), the pool $\{a,b,e\}$ consists of rules covering $\{p_1,n_1\}$, $\{p_2,n_2\}$ and $\{p_1,n_2\}$, respectively, with two positives and two negatives. For $S_a=\{a\}$, $S_b=\{b\}$, $L=2$ and $\mathcal A=\{S_a,S_b\}$, the base HV is $1/4$. Enumerating all one-rule additions gives $G(S_a\mid\mathcal A)=1/4$ and $G(S_b\mid\mathcal A)=5/12$.

\subsection{Dominance Reversal}
\label{sec:structural-dominance}
\begin{proposition}[Dominance Reversal]
\label{prop:dominance_reversal}
Let $A\succ B$ be equal-cardinality states on one split and $q$ a common feasible addition. For $X\in\{A,B\}$, write $T_X^q=T_X+|C^+(q)\setminus C^+(X)|$ and $F_X^q=F_X+|C^-(q)\setminus C^-(X)|$. Then $B\cup\{q\}\succ A\cup\{q\}$ exactly when
\begin{equation}
    T_B^q\geq T_A^q,\qquad T_B^qF_A^q\geq T_A^qF_B^q,
    \label{eq:reversal_iff}
\end{equation}
with at least one inequality strict.
\end{proposition}
\begin{proof}
Recall compares TP counts on the shared split. Since $A\succ B$, $T_A>0$ and the recall inequality makes both precision denominators positive. Cross-multiplying the precision inequality and cancelling $T_A^qT_B^q$ gives the second inequality, preserving strictness.
\end{proof}

\begin{corollary}[Overlap-Based Sufficient Condition]
\label{cor:overlap_reversal}
Under the proposition's assumptions, with $\omega_X^\pm=|C^\pm(q)\cap C^\pm(X)|$, reversal follows if
\begin{equation}
    \omega_A^+-\omega_B^+\geq T_A-T_B,\qquad
    \omega_B^--\omega_A^-\geq F_B-F_A,
    \label{eq:overlap_sufficient}
\end{equation}
with at least one inequality strict.
\end{corollary}
\begin{proof}
The differences between the two sides are $T_B^q-T_A^q$ and $F_A^q-F_B^q$, respectively. Their signs and strictness imply Eq.~\eqref{eq:reversal_iff}.
\end{proof}
The first inequality in Eq.~\eqref{eq:overlap_sufficient} is the exact recall threshold. The second ensures that $B\cup\{q\}$ has no more false positives. The cross-product condition in Eq.~\eqref{eq:reversal_iff} also permits an increase in false positives when the TP gain is large enough. For example, counts $(10,1)$ and $(9,2)$ can become $(10,2)$ and $(19,3)$ after a common addition. The second child has more false positives, yet $19\cdot2>10\cdot3$ and its recall is higher. In the Australian example (Figure~\ref{fig:structural-examples}(c--d)), $q$ adds $7$ and $25$ positives to $S_F$ and $S_D$, respectively, and one negative to each.

\subsection{Information in Current Objectives}
\label{sec:structural-implications}
\begin{corollary}[Objective-Only Rankings]
\label{cor:objective_only_selection}
\leavevmode\par
No deterministic rank $R(S;\mathcal A)=\psi(\mathbf f(S),\mathcal F(\mathcal A))$ agrees with the strict order of $G(S\mid\mathcal A)$ on every rule pool.
\end{corollary}
\begin{proof}
In the three-rule example, $\mathbf f(S_a)=\mathbf f(S_b)$ and the current front is shared, so $R(S_a;\mathcal A)=R(S_b;\mathcal A)$. Their gains are $1/4$ and $5/12$, respectively, which the tied ranks cannot distinguish.
\end{proof}
If $C(S)=C(T)$ and $|S|\leq |T|$ on one split, every feasible extension of $T$ is reproducible from $S$ with at most as many rules, since adding a rule already in $S$ adds no coverage. Under exhaustive expansion, a minimum-cardinality representative of each coverage state therefore preserves reachable objectives. These results motivate retaining distinct candidates with equal objective coordinates and admitting dominated candidates to the expansion pool. The output archive can still retain only nondominated solutions.

\section{InTimeRS}
\label{sec:method}
\subsection{Eligibility, Ranking and Execution}
\label{sec:method-overview}
The pool $\mathcal U_t$ retains all distinct generated rule subsets, including objective ties and dominated states; unselected parents are not carried forward. The output archive remains $\mathcal A_t=\operatorname{ND}_{\rm tr}(\mathcal A_t^-\cup\mathcal U_t)$ (Figure~\ref{fig:intimers-overview}). Width $k_t$ limits parents, whereas $L$ limits rules per set. Starting at singletons allows at most $L-1$ additions along a path.

Partition candidates into $\mathcal U_t^N$ at nondominated training coordinates of $\mathcal A_t^-\cup\mathcal U_t$ and the external remainder $\mathcal U_t^D$. For $m_t=\min(k_t,|\mathcal U_t|)$ reserve $\min(\lfloor\eta m_t\rfloor,|\mathcal U_t^D|)$ external seats, with $\eta=.2$. Select front seats first; either group fills shortages in the other. At position $j$, let $\mathcal S_{t,j-1}$ contain selected parents, and recompute normalized training/validation HVC ranks $\widetilde h^{\rm tr}_{t,j},\widetilde h^{\rm va}_{t,j}$ relative to $\mathcal A_t^-\cup\mathcal S_{t,j-1}$. With $\mathcal C_{t,j}$ its union of training coverages, maximize
\begin{equation}
\begin{aligned}
\nu_{t,j}(S)&=\frac{|C_{\rm tr}(S)\setminus\mathcal C_{t,j}|}{\max(|C_{\rm tr}(S)|,1)},\\
s_{t,j}(S)&=\min(\widetilde h^{\rm tr}_{t,j}(S),\widetilde h^{\rm va}_{t,j}(S))+.25\nu_{t,j}(S).
\end{aligned}\label{eq:main_selector}
\end{equation}
Within the eligible group, distinct ascending HVC values receive ranks $0,1/(u-1),\ldots,1$, where $u$ is their count; a constant vector receives $.5$. Ties in score prefer validation HVC, training HVC, $\nu$, fewer rules, then earlier input index. The class-blind $\nu$ rewards additional coverage beyond the reference union. It differs from the class-specific overlap with a specified new rule in Proposition~\ref{prop:equal_objective_divergence}; it is a diversity heuristic, not a model of $G$.

Define the validation quality of a training-filtered archive and realized batch response by
\begin{equation}
\begin{aligned}
\mathcal H_{\rm va}(X)&=\operatorname{HV}(\mathcal F_{\rm va}(\operatorname{ND}_{\rm tr}(X))),\\
J_t(\mathcal B)&=\mathcal H_{\rm va}(\mathcal A_t\cup\operatorname{Ch}(\mathcal B))-\mathcal H_{\rm va}(\mathcal A_t).
\end{aligned}\label{eq:expansion_response}
\end{equation}
Unlike single-parent $G$ on one split, $J_t$ uses validation after training filtering and can be negative. Selection precedes child evaluation; its response informs later widths.

\begin{algorithm}[t]
\caption{InTimeRS}\label{alg:intimers}
\begin{algorithmic}[1]
\Require Rule pool $\mathcal R$, cardinality limit $L$, widths $\mathcal K$, work cap $E$
\State $\mathcal A_0^-\gets\varnothing$; $\mathcal U_0\gets\{\{r\}:r\in\mathcal R\}$
\State $M_0\gets I$; $\mathbf b_0\gets0$
\For{$t=0,\ldots,L-1$}
\State $\mathcal A_t\gets\operatorname{ND}_{\rm tr}(\mathcal A_t^-\cup\mathcal U_t)$; record $\mathcal A_t$
\If{$t=L-1$ or $\mathcal U_t=\varnothing$} \State \textbf{break} \EndIf
\State Form feasible $\mathcal K_t$ under the complete-batch work guard
\If{$\mathcal K_t=\varnothing$} \State \textbf{break} \EndIf
\State Observe $\mathbf x_t$; choose $k_t$ by warm-up or Eq.~\eqref{eq:intime_width_decision}
\State Select $\mathcal B_t$ using Eq.~\eqref{eq:main_selector} and the group quota
\State Generate $\mathcal U_{t+1}$ by Eq.~\eqref{eq:constructive_search}
\State Observe $r_t$; update $M_{t+1},\mathbf b_{t+1}$
\State $\mathcal A_{t+1}^-\gets\mathcal A_t$
\EndFor
\State \Return recorded archives for validation-only output selection
\end{algorithmic}
\end{algorithm}

\subsection{Optional Run-Local Width Adaptation}
\label{sec:method-intime}
Let $\mathcal K=\{10,15,\ldots,40\}$ and $z(k)=(k-25)/15$. Each search starts a fresh unit-regularized ridge model, with
\begin{equation}
\boldsymbol\phi(\mathbf x,k)=[1,\mathbf x^\top,z(k),z(k)^2,z(k)\mathbf x^\top]^\top.
\label{eq:intime_joint_feature}
\end{equation}
The controller summarizes completed rounds using seven features: normalized maximum child HVC and its decrease, the training--validation HV gap, recent validation gain, candidate coverage similarity, search progress and archive growth. The features are clipped and rescaled before fitting.

After expansion, normalize $J_t$ by remaining validation HV:
\begin{equation}
r_t=\operatorname{clip}\left(\frac{J_t(\mathcal B_t)}{\max(1-\mathcal H_{\rm va}(\mathcal A_t),.01)},-1,1\right).
\label{eq:intime_response}
\end{equation}
With $M_0=I$, $\mathbf b_0=0$, $\widehat{\boldsymbol\theta}_t=M_t^{-1}\mathbf b_t$, choose
\begin{equation}
\begin{aligned}
k_t\in\arg\max_{k\in\mathcal K_t}\{&\widehat{\boldsymbol\theta}_t^\top\boldsymbol\phi(\mathbf x_t,k)\\
&+.3\sqrt{\boldsymbol\phi(\mathbf x_t,k)^\top M_t^{-1}\boldsymbol\phi(\mathbf x_t,k)}\}.
\end{aligned}\label{eq:intime_width_decision}
\end{equation}
Then update, for the executed feature vector $\boldsymbol\phi_t$,
\begin{equation}
M_{t+1}=M_t+\boldsymbol\phi_t\boldsymbol\phi_t^\top,\quad
\mathbf b_{t+1}=\mathbf b_t+r_t\boldsymbol\phi_t.
\label{eq:intime_model_update}
\end{equation}
The exploration term follows contextual-bandit practice~\cite{LiEtAl2010ContextualBandit}. A seven-step warm-up tries widths $40,35,\ldots,10$. The model first selects width at decision~8 and then chooses among feasible values adjacent to or equal to the previous width.
\section{Experiments}
\label{sec:experiments}\label{sec:results}
\paragraph{Experimental setup.}
We use five paired 6:2:2 splits per dataset to compare InTimeRS, PORS-HVC-$k10$~\cite{wen2024pors}, NSGA-II~\cite{DebEtAl2002NSGAII}, Balanced NSGA-II~\cite{DoerrIvanKrejca2025BalancedNSGAII}, and SMS-EMOA~\cite{BeumeNaujoksEmmerich2007SMSEMOA} with archive reuse~\cite{RenLiangLiQian2026ArchiveReuse} (SMS-EMOA+AR) on six datasets. On each split, all methods use the same 500 distinct leaf rules from a class-balanced forest trained on the training set (100 trees, depth 6, leaf size 10). All methods use $L=50$ and a ceiling of $700{,}000$ candidate evaluations. From 21 checkpoints in each method's native search, we select the earliest archive attaining the highest validation HV. InTimeRS also uses validation for ranking and width feedback. Test labels are reserved for final evaluation.

Constructive search evaluates complete batches within the rule and evaluation caps. PORS retains earlier nondominated sets in its archive and selects new parents from surviving children. HV uses reference point $(0,0)$. For rule count, we take the smallest rule set at each distinct point on the selected front and average its size across points.

\subsection{Test-Front Quality}
\begin{table*}[!t]
\centering\small\setlength{\tabcolsep}{3pt}
\begin{tabular*}{\textwidth}{@{\extracolsep{\fill}}llrrrrr@{}}
\toprule
\textbf{Dataset} & \textbf{Metric} & \textbf{NSGA-II} & \textbf{PORS-HVC-$k10$} & \textbf{Balanced NSGA-II} & \textbf{SMS-EMOA+AR} & \textbf{InTimeRS}\\
\midrule
\textbf{Fraud} & HV & $0.8133\pm0.0270$ & $0.8215\pm0.0278$ & $0.8123\pm0.0290$ & $0.8193\pm0.0228$ & $\mathbf{0.8266}\pm0.0239$\\
 & IGD+ & 0.0158 & 0.0147 & 0.0165 & 0.0144 & \textbf{0.0107}\\
 & Rules & 14.23 & \textbf{5.95} & 17.32 & 15.02 & 6.17\\
\specialrule{0.4pt}{0.65pt}{0.65pt}
\textbf{Bank} & HV & $0.4000\pm0.0104$ & $0.3953\pm0.0095$ & $0.3998\pm0.0104$ & $0.3983\pm0.0107$ & $\mathbf{0.4050}\pm0.0089$\\
 & IGD+ & 0.0057 & 0.0121 & 0.0059 & 0.0058 & \textbf{0.0039}\\
 & Rules & 42.44 & \textbf{28.04} & 42.61 & 43.40 & 34.39\\
\specialrule{0.4pt}{0.65pt}{0.65pt}
\textbf{Australian} & HV & $0.8298\pm0.0424$ & $0.8711\pm0.0256$ & $0.8299\pm0.0464$ & $0.8265\pm0.0352$ & $\mathbf{0.8739}\pm0.0378$\\
 & IGD+ & 0.0291 & \textbf{0.0171} & 0.0272 & 0.0296 & 0.0220\\
 & Rules & 19.70 & 7.97 & 19.73 & 17.51 & \textbf{7.38}\\
\specialrule{0.4pt}{0.65pt}{0.65pt}
\textbf{German} & HV & $0.5012\pm0.0619$ & $0.5237\pm0.0591$ & $0.5211\pm0.0545$ & $0.5235\pm0.0576$ & $\mathbf{0.5367}\pm0.0454$\\
 & IGD+ & 0.0399 & 0.0319 & 0.0246 & \textbf{0.0177} & 0.0193\\
 & Rules & 17.26 & \textbf{9.30} & 17.12 & 17.29 & 10.38\\
\specialrule{0.4pt}{0.65pt}{0.65pt}
\textbf{MAGIC} & HV & $0.7080\pm0.0160$ & $0.7103\pm0.0152$ & $0.7089\pm0.0162$ & $0.6952\pm0.0136$ & $\mathbf{0.7182}\pm0.0135$\\
 & IGD+ & 0.0046 & 0.0166 & \textbf{0.0041} & 0.0060 & 0.0097\\
 & Rules & 47.93 & \textbf{27.71} & 47.91 & 48.27 & 33.41\\
\specialrule{0.4pt}{0.65pt}{0.65pt}
\textbf{QSAR} & HV & $0.7471\pm0.0646$ & $0.7594\pm0.0426$ & $0.7527\pm0.0694$ & $0.7355\pm0.0547$ & $\mathbf{0.7728}\pm0.0600$\\
 & IGD+ & 0.0247 & 0.0284 & \textbf{0.0193} & 0.0319 & 0.0209\\
 & Rules & 19.19 & 11.19 & 18.70 & 18.02 & \textbf{8.79}\\
\bottomrule
\end{tabular*}
\caption{Test-front quality over five paired trials per dataset. HV shows mean $\pm$ sample SD. IGD+ uses the nondominated union of all five test fronts for each dataset and trial. Bold marks the best mean per row.}\label{tab:five-trial-quality}
\end{table*}

InTimeRS achieves the highest mean test HV on all six datasets (Table~\ref{tab:five-trial-quality}). Against PORS, it gains $0.0028$--$0.0134$ in mean HV, wins 24 of 30 paired HV comparisons, and lowers mean IGD+ on five datasets. It also yields the smallest mean rule counts on Australian and QSAR among the five methods.

On MAGIC, the paired HV gain over PORS is $0.00783\pm0.00318$ (mean $\pm$ sample SD, $n=5$). The five-method Friedman test on six dataset blocks (five-trial means) gives $\chi^2_4=15.7333$ ($p=0.00340$). Exact two-sided Wilcoxon signed-rank tests on the same blocks give Holm-adjusted $p=0.125$ for each of the four baselines against InTimeRS.

\subsection{Measured Work and Quality at a Short Budget}
\begin{table}[t]
\centering\small\setlength{\tabcolsep}{5pt}
\begin{tabular*}{\columnwidth}{@{\extracolsep{\fill}}lrrr@{}}
\specialrule{0.8pt}{0pt}{1pt}
Method & Distinct children & Time (s) & Peak MiB\\
\specialrule{0.5pt}{0.4pt}{0.4pt}
O & 373,465 & 15.65 & 641.35\\
F & 376,856 & 15.50 & 358.99\\
PORS & 377,668 & 13.48 & 175.88\\
NSGA-II & 350,166 & 72.81 & 115.34\\
Balanced & 350,748 & 67.38 & 111.98\\
SMS+AR & 335,502 & 125.55 & 163.26\\
\specialrule{0.8pt}{1pt}{0pt}
\end{tabular*}
\caption{Australian short-budget costs over five runs. Distinct children are counted per run and summed, as are parent expansions (O/F/PORS: 765/768/770). Search time and single-process peak working set are per-run means. Memory includes initialization.}\label{tab:cost}
\end{table}
In Table~\ref{tab:cost}, NSGA-II and Balanced NSGA-II finish whole generations at $75{,}600$ child requests. The other methods use $75{,}626$. Counts include repeat requests. Counts and search time exclude initialization.

On Bank, search times under native stopping rules (five-run mean $\pm$ sample SD, min) are $60.43\pm10.45$ for O, $21.92\pm3.69$ for PORS, $226.98\pm27.75$ for NSGA-II, $233.45\pm27.21$ for Balanced NSGA-II, and $296.40\pm35.24$ for SMS+AR, timed separately.

At $75{,}626$ requests, InTimeRS warm-up (O) leads validation-tuned fixed width (F) and PORS on all three quality metrics and beats PORS in four of five HV pairs. For O/F/PORS, mean HV is $0.89502/0.88865/0.88041$, IGD+ is $0.01599/0.02518/0.02257$, and rule count is $5.27/6.36/5.75$. O and F share the engine, eligibility, and selector. F selects $k$ from $\{10,20,30,40\}$ on validation. The full grid uses 20 runs, $1{,}512{,}520$ requests, $312.42$ search seconds, and $10{,}000$ initial structures.

\subsection{Eligibility and Validation Information}
\label{sec:eligibility-results}
\begin{table}[t]
\centering\small\setlength{\tabcolsep}{3pt}
\begin{tabular}{lcc}
\toprule
Ranking signal & Front-only & Broad\\
\midrule
Training + coverage & $0.88589\pm0.03283$ & $0.89097\pm0.03351$\\
$+$Validation & $0.88101\pm0.04630$ & $0.88727\pm0.02564$\\
\bottomrule
\end{tabular}
\caption{Australian eligibility and ranking at fixed $k=10$. Values are test HV (mean $\pm$ sample SD, five pairs). Each run uses $75{,}626$ child requests. All settings use coverage diversity and validation-based output selection.}\label{tab:pool-analysis}
\end{table}
Both pools retain distinct tied nondominated states. The broad pool adds off-front states. Each run starts 154 parent expansions. Mean distinct counts for front-only/broad eligibility are $75{,}521.8/75{,}496.6$ with training-only ranking and $75{,}515.6/75{,}504.0$ with validation-aware ranking.

The broad pool raises mean test HV by $0.00507$ with training-only ranking and $0.00626$ with validation-aware ranking, with gains in four of five pairs in each setting (Table~\ref{tab:pool-analysis}). At $190{,}000$ requests on Bank and Australian, broad eligibility leads with validation-aware ranking and front-only eligibility leads with training-only ranking.

\paragraph{Selector and operating-point results.}
With broad eligibility and fixed $k=10$, adding $\nu$ to HVC raises mean HV from $0.3966$ to $0.3970$ on Bank and from $0.7078$ to $0.7094$ on MAGIC. The full, Jaccard-farthest-first, and random selectors yield $0.3970/0.3958/0.3936$ on Bank and $0.7094/0.7090/0.7069$ on MAGIC. On the MAGIC test fronts, the best recall at precision $\geq0.90$ averages $0.38894$ for InTimeRS and $0.37115$ for PORS across five paired trials.

For the trajectory analysis, let $o_t$ be the selected parents' mean coverage Jaccard similarity and $q_t$ the maximum training child HVC normalized by its first positive maximum. $R$ is the fraction of rounds in streaks of at least three consecutive rounds with $o_t\geq0.55$, $q_t\leq0.10$, and $\Delta\mathrm{HV}_{\rm va}\leq10^{-4}$. $H$ counts the fraction with $\Delta\mathrm{HV}_{\rm tr}>10^{-4}$ and $\Delta\mathrm{HV}_{\rm va}<-10^{-4}$. Both metrics are observational.

\begin{table}[!t]
\centering
\small
\begin{tabular}{lcccc}
\toprule
Data & $k$ & HV $\uparrow$ & IGD+ $\downarrow$ & Rules $\downarrow$ \\
\midrule
Bank & 10 & 0.3970 & 0.0114 & \textbf{29.60} \\
 & 20 & 0.4064 & 0.0051 & 34.60 \\
 & 30 & \textbf{0.4076} & \textbf{0.0037} & 35.36 \\
 & 40 & 0.4064 & 0.0043 & 37.51 \\
\cmidrule(lr){1-5}
MAGIC & 10 & 0.7126 & 0.0177 & \textbf{28.99} \\
 & 20 & 0.7205 & 0.0094 & 34.58 \\
 & 30 & \textbf{0.7234} & 0.0060 & 36.53 \\
 & 40 & 0.7232 & \textbf{0.0054} & 38.42 \\
\cmidrule(lr){1-5}
Fraud & 10 & 0.8265 & 0.0166 & 7.11 \\
 & 20 & \textbf{0.8314} & \textbf{0.0154} & 6.03 \\
 & 30 & 0.8254 & 0.0187 & 5.09 \\
 & 40 & 0.8251 & 0.0166 & \textbf{4.88} \\
\bottomrule
\end{tabular}
\caption{Fixed-width sensitivity within InTimeRS. Bold marks the best mean across widths for each dataset and metric.}
\label{tab:fixed-width-sensitivity}
\end{table}

\begin{table*}[!t]
\centering\small\setlength{\tabcolsep}{3pt}
\begin{tabular}{llllccc}
\toprule
Policy & Eligibility & Selector & Width / updates & Bank & MAGIC & Fraud\\
\midrule
Online & Broad & Train+val+$\nu$ & Warm-up then model / yes & 0.4050/34.39 & 0.7182/33.41 & 0.8266/6.17\\
Fixed & Native PORS & Native HVC & $k10$ / none & 0.3953/28.04 & 0.7103/27.71 & 0.8215/5.95\\
Blind & Native PORS & Native HVC & Uniform $\mathcal K$ / none & 0.4006/28.51 & 0.7153/32.11 & 0.8239/4.82\\
\bottomrule
\end{tabular}
\caption{Complete policies, with mean test HV / mean rule count. Online and Fixed reuse InTimeRS and PORS results from Table~\ref{tab:five-trial-quality}. Blind draws PORS widths uniformly from $\mathcal K$.}\label{tab:whole-policy-diagnostic}
\end{table*}

\begin{table}[t]
\centering\small
\begin{tabular}{lrrr}
\toprule
Dataset & Fixed $k20$ & Online & Zero mean\\
\midrule
Bank & 0.40127 & 0.39174 & 0.39174\\
MAGIC & 0.67694 & 0.63692 & 0.63692\\
Fraud & 0.83358 & 0.82658 & 0.82658\\
Australian & 0.88509 & 0.87388 & 0.87388\\
QSAR & 0.77710 & 0.77282 & 0.77282\\
\bottomrule
\end{tabular}
\caption{Mean test HV at validation-selected checkpoints over five paired cases per dataset, under a common cap of $445{,}267$ core training and validation calls, including initialization and repeats. Online reuses Table~\ref{tab:five-trial-quality} outputs on Fraud, Australian, and QSAR. Zero mean sets $\mathbf b_t=0$, retaining uncertainty and context updates.}
\label{tab:checkpoint-width-control}
\end{table}

\subsection{Search Trajectories}
\begin{figure}[!t]
\centering
\includegraphics[width=\columnwidth]{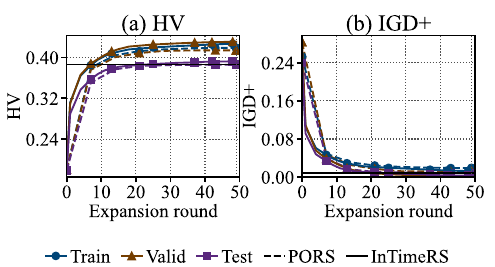}
\caption{HV and IGD+ by expansion round. Horizontal lines mark the PORS test endpoints.}
\label{fig:front-quality-rounds}
\end{figure}

\begin{figure}[!t]
\centering
\includegraphics[width=\columnwidth]{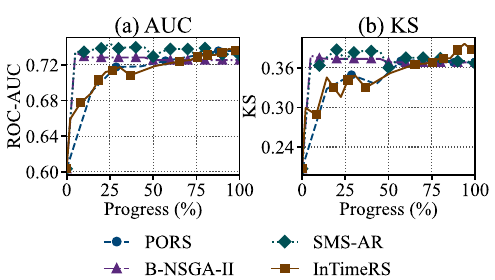}
\caption{Test ROC-AUC and KS by share of native search completed (rounds, generations, or iterations).}
\label{fig:decision-metrics-native-progress}
\end{figure}

Figures~\ref{fig:front-quality-rounds} and~\ref{fig:decision-metrics-native-progress} show example search trajectories on Bank. InTimeRS surpasses the final plotted PORS test HV. For ROC-AUC and KS, instance scores count matching rules in the archive member selected by validation ROC-AUC at each checkpoint.

\begin{figure}[!t]
\centering
\includegraphics[width=\columnwidth]{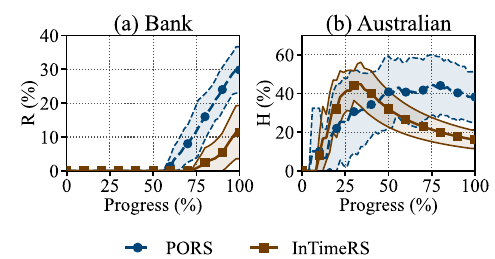}
\caption{Cumulative $R$ on Bank and $H$ on Australian along normalized within-run progress. Thick lines with markers show means over five paired trials. Thin lines bound one sample SD, dashed for PORS and solid for InTimeRS.}
\label{fig:commitment-convergence}
\end{figure}

Figure~\ref{fig:commitment-convergence} records cumulative $R$ and $H$ on Bank
and Australian, respectively. These descriptive rates use the preceding
thresholds, with equal weight per decision round.

\subsection{Width Sensitivity and Complete Policies}

With eligibility and ranking fixed, $k=30$ gives the highest mean HV on Bank and MAGIC, and $k=20$ on Fraud (Table~\ref{tab:fixed-width-sensitivity}). InTimeRS leads the complete-policy comparison on all three (Table~\ref{tab:whole-policy-diagnostic}). At the common call cap, fixed $k=20$ gives the highest mean HV on all five datasets, and the adaptive settings tie in test HV at all 25 selected checkpoint pairs (Table~\ref{tab:checkpoint-width-control}).

\section{Conclusion}
\label{conclusion}
Coverage overlap can make a currently inferior rule set lead to a better descendant. InTimeRS separates output archiving from expansion eligibility and achieves the highest mean test HV on all six datasets in the five-method comparison. The Australian short-budget control shows a gain from broader eligibility under both rankings. We evaluate InTimeRS on binary classification benchmarks, leaving multiclass rule-set search for further study. Future work will explore extending this approach to agentic reinforcement learning and expert routing in mixture-of-experts (MoE) models. Considering alternatives with low immediate scores could help agents discover higher-return action sequences and help MoE routers identify useful experts with low initial routing scores.

\section*{Acknowledgments}
We thank the anonymous reviewers for their constructive feedback. We thank each co-author for their outstanding contributions to this work.

\bibliography{paper8622_references}

\end{document}